\documentclass[10pt,twocolumn]{article}

\usepackage[T1]{fontenc}
\usepackage[utf8]{inputenc}
\usepackage{mathptmx}
\usepackage[letterpaper,margin=0.8in,columnsep=0.3in]{geometry}
\usepackage{amsmath,amssymb}
\usepackage{booktabs}
\usepackage{multirow}
\usepackage{graphicx}
\usepackage{xcolor}
\usepackage{microtype}
\usepackage{enumitem}
\usepackage[numbers,sort&compress]{natbib}
\usepackage[hidelinks]{hyperref}

\hypersetup{
  pdftitle={Leveraging Joint Subject-Preheader-Sender Encoding for Transformer based Email Open Rate Prediction},
  pdfauthor={Madhav Sagar Sudam, Daniel Lorenzo, Huiyi Tan, Steven SanPietro, Ashish Verma}
}

\title{Leveraging Joint Subject-Preheader-Sender Encoding for\\
Transformer based Email Open Rate Prediction}

\author{%
  Madhav Sagar Sudam \quad Daniel Lorenzo \quad Huiyi Tan\\
  Steven SanPietro \quad Ashish Verma\\[4pt]
  ActiveCampaign\\
  Chicago, Illinois, USA\\[2pt]
  {\small\texttt{\{msagar, dlorenzo, htan, ssanpietro, averma\}@activecampaign.com}}
}
\date{}

\begin{document}

\maketitle

\begin{abstract}
Open rate prediction is a foundational component of content recommendation in email marketing automation platforms. Subject line, pre-header text and sender details, together constitute the inbox-visible content a recipient sees before deciding whether to open an email. Prior work has relied mainly upon hand-crafted features extracted from subject line alone, leaving pre-header text and sender information entirely unexploited. We present a BERT based regression model that jointly encodes subject line, pre-header text, sender email domain, and industry vertical, all within a single sequence, enabling the model to capture semantic, syntactic, and structural signals. To the best of our knowledge, this is the first attempt to incorporate such a comprehensive representation of signals for open rate estimation. Signals that required hand-crafting earlier, such as, presence of emojis, currency tokens, punctuation patterns, and personalization markers, are all encoded implicitly and learned from data. The model is trained on more than 3.4 million campaigns from more than 43,000 companies spanning across 15 industry verticals with sanitized open signal obtained after removing any bot activity. Our model achieves RMSE of 0.091 and R-squared of 0.63 on the held-out test set, outperforming strong baseline models including XGBoost, Bi-LSTM and SVM trained with TF-IDF, bag of words, word2vec embeddings. Ablation experiments were performed to establish the relative contribution of different input signals. Further, attribution analysis was performed using Integrated Gradients to surface the most influential per-field tokens, providing interpretable, field-level content signals for campaign optimization.
\end{abstract}

\noindent\textbf{Keywords:} email open rate prediction, marketing automation, transformer models, engagement prediction, email marketing

%% ---------------------------------------------------------------
\section{Introduction}
\label{sec:intro}

Email marketing occupies a unique position in the recommender systems
landscape: unlike traditional item recommendation, where a system selects
\emph{what} to show a user, email campaign recommendation must also
optimise \emph{how} a message is composed---its subject line, preview text,
personalization---to maximize the probability that the recipient engages.
Open rate, defined as the fraction of delivered emails opened by human
recipients, is the primary upstream engagement signal.
Predicting open rate from inbox-visible content therefore functions as a
\emph{content-quality scoring} component within a broader email
recommendation pipeline, directly analogous to click-through rate (CTR)
prediction in display advertising.

\subsection{Related Work}
\label{sec:related}

\citet{balakrishnan2014learning} established the foundational framework to predict open rate
using the keywords present in the subject lines and their historical performance.  They evaluated the contribution of individual
keywords to overall open rates based on an iterative method, called Attribution Scoring.
They combined different features based on keywords and syntax using a random forest
model trained on about 100,000 subject lines.
\citet{conceicao2019factors} framed the open rate prediction as binary classification problem
(above/below mean open rate), with hand-crafted features, such as, number of keywords,
punctuations, digits, personalization tags, etc. from subject line and pre-header text. However,
their dataset contained only 217 Spanish marketing campaigns in the financial domain. They used Decision
Trees, Random Forest and Gradient Boosting methods to achieve 82\% classification accuracy.

\citet{paulo2022leveraging} also formulated the open rate prediction as an ordinal multi-class
classification problem using different bins of the open rate values. They used structural features, such as,
capitalization percentage, punctuation marks, emojis etc, combined with semantic part using bag of words
and past performance of keywords.
They trained multiple models such as Neural Networks, Na\"{\i}ve Bayes,
SVM, and Random Forest on 140,000 emails spanning Education, Marketing,
Retail, and Hotels verticals, achieving accuracy of up to 62.4\% and F1-score of
62.2\%. The sender's country and business sector were included as
categorical features alongside the subject line. However, pre-header text was not used by them.

\citet{joshi2023ngramlstm} proposed NLORP, an approach combining N-gram with LSTM
that works by averaging historical open rates of
the top-five non-overlapping trigrams in the subject line and falling back
to an LSTM for out-of-vocabulary trigrams.
The method was evaluated on a small dataset of 300+
subject lines sourced from the internet, using the metric,
\emph{Error\_accuracy@C}: the percentage of predictions falling
within a user-defined absolute error tolerance $C$. They achieved 84\%
accuracy at $C=0.10$.

In one of the most recent works, \citet{santos2024learning} used regression models
trained on sender features (sender open rate, send
volume, temporal context) combined with text
embeddings from TF-IDF, Word2Vec, and OpenAPI embedding, achieving
RMSE of 5.16 and R$^2$ of 77.53\%. However, the experiment was on a
small dataset of 4,285 Brazilian
Portuguese campaigns only.

\textbf{Personalisation signals.}
\citet{sahni2018personalization} conducted pre-registered randomized
controlled trials with millions of recipients, finding that adding a
recipient's first name to the subject line increased opens by 20\%
(from 9.05\% to 10.80\%), sales leads by 31\%, and reduced unsubscribes
by 17\%, operating through selective attention rather than informational
content.
\citet{defau2023personalized} attempted to replicate this finding in a
non-commercial population and found no statistically significant effect,
suggesting the benefit may erode as personalization becomes ubiquitous. However,
they found adding surname of the recipient does have a positive effect on open rates
and click-through rates.
Both studies are observational rather than model-based predictions.
Beyond academic studies, industry benchmarking provides empirical motivation
for modelling preheader content.
\citet{getresponse2020} analysed 5.5 billion emails sent across 126 countries
and 19 industries, finding that campaigns using a custom pre-header achieved a
mean open rate of 22.3\% compared to 19.3\% for those without one. In spite of this
correlational evidence, using pre-header text for predictive modeling hasn't been explored much.

As described above, most of the prior work relied upon hand-crafted features such as, using specific keywords, punctuation marks or personalization tags which requires domain experts to explicitly identify them. Further, the use of fields other than subject-line, even though recognized as important empirically, has been limited to predict the open rates.
The proposed approach in this paper addresses these limitations. First, the proposed BERT based modeling subsumes the entire feature engineering stage within a single pre-trained encoder~\cite{devlin2019bert} obviating the need for any hand crafted features.  Second, we also combine subject-line with pre-header text, industry vertical and email domain of the sender to capture all the signals available in a comprehensive manner.
Here are our main contributions discussed in this paper:

\begin{enumerate}[leftmargin=*,topsep=2pt,itemsep=1pt]
  \item \textbf{Comprehensive inbox-signal encoding.}
        We present the first ML model to jointly encode all four
        inbox-visible fields---subject line, preheader text, sender
        domain, and industry vertical---within a single BERT sequence,
        replacing hand-crafted feature pipelines with end-to-end
        learned representations.
  \item \textbf{Large-scale evaluation.}
       To the best of our knowledge, this is first email open rate predictive modeling work which uses over 3.4~million
        email campaigns across 15~industry
        verticals and six major languages.
  \item \textbf{Field-level attribution analysis.}
        We also provide word-level attribution scores for subject-line and pre-header text
        at an email level using Integrated Gradients~\cite{sundararajan2017axiomatic}.
        We believe this is also the first of its kind contribution specially for pre-header text.
\end{enumerate}

%% ---------------------------------------------------------------
\section{Proposed Approach}
\label{sec:model}

\subsection{Input Representation}
Following the approach of \citet{devlin2019bert}, we represent all
four fields as a single token sequence fed to the BERT encoder.
The sequence is constructed as:
\begin{equation}
  \texttt{[CLS]}\ s\ \texttt{[SEP]}\ p\ \texttt{[SEP]}\ d\
  \texttt{[SEP]}\ v\ \texttt{[SEP]}
  \label{eq:input}
\end{equation}
where $s$ is the subject line, $p$ is the preheader text, $d$ is the
sender domain, and $v$ is the industry vertical label.
Token type IDs assign segment~0 to the subject line and segment~1 to
the remaining fields.
Sequences are padded or truncated to a maximum length of 128 tokens
using \texttt{longest\_first} truncation.
The vocabulary of \texttt{bert-base-uncased} maps emoji to
\texttt{[UNK]}, numeric tokens to their surface-form word pieces, and
personalisation markers such as \texttt{\{\{first\_name\}\}} to a
distinctive sequence \texttt{[\,\{,\,\{,first,\_name,\}\,\}]},
allowing the model to learn associations between these structural
signals and open rate without explicit feature flags.

\subsection{Model Architecture}
Our model is built on top of
\texttt{bert-base-uncased}~\cite{devlin2019bert}, a 12-layer transformer
encoder~\cite{vaswani2017attention} with 110M parameters.
The architecture has two components: a BERT encoder that
produces a contextual representation of the input sequence, followed by a
regression head.

\textbf{Regression head.} We replace BERT's default single-linear classification
head with a two-layer MLP regression head:

\begin{equation}
  \hat{y} = W_2\,\text{ReLU}\!\left(W_1\,\text{Dropout}_{0.3}
    \!\left(\mathbf{h}_{\texttt{[CLS]}}\right) + b_1\right) + b_2
  \label{eq:model}
\end{equation}

\noindent where $W_1 \in \mathbb{R}^{256 \times 768}$, $b_1 \in \mathbb{R}^{256}$,
$W_2 \in \mathbb{R}^{1 \times 256}$, and $b_2 \in \mathbb{R}$.
Dropout~\cite{srivastava2014dropout} ($p = 0.3$) is applied before both linear layers to regularise the
high-dimensional BERT representation. The output $\hat{y}$ is an unbounded
scalar; no sigmoid is applied, so the model is free to predict open rates
outside $[0, 1]$ during training. Predictions are clipped to $[0, 1]$ at
inference time. The regression head adds about 200K parameters. All the parameters are fine-tuned
end-to-end.

To compare the performance with other models in the BERT family, we also trained
RoBERTa-base, which excludes the Next Sentence Prediction (NSP) task from pre-training
to provide more flexibility in input composition, and DistilBERT-base, which is smaller
version of BERT with only 6-layers and 60\% parameters for faster inferencing.

\subsection{Training Details}
\label{sec:training}

\textbf{Objective.} We minimise mean squared error (MSE) between predicted and
actual open rate values:
\begin{equation}
  \mathcal{L} = \frac{1}{N}\sum_{i=1}^{N}(\hat{y}_i - y_i)^2
  \label{eq:loss}
\end{equation}

\begin{figure}[h]
  \centering
  \includegraphics[width=\columnwidth]
    {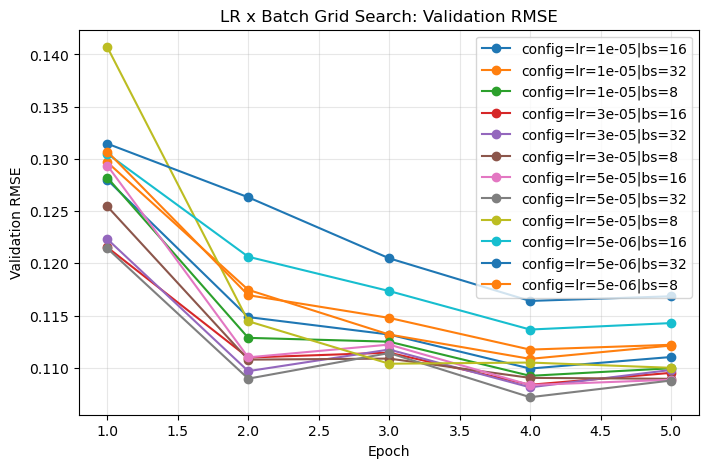}
  \caption{Hyperparameter grid search: validation RMSE for
  all learning rate $\times$ batch size combinations.}
  \label{fig:hp_grid}
\end{figure}

\begin{figure}[h]
  \centering
  \includegraphics[width=\columnwidth]
    {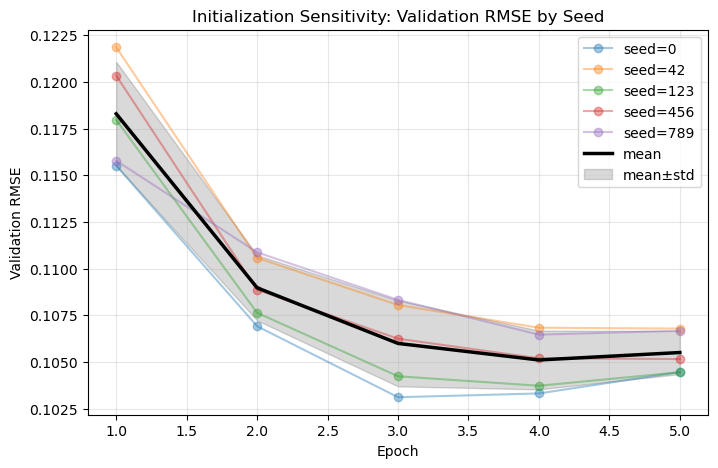}
  \caption{Initialization sensitivity: validation RMSE per epoch
  for five random seeds}
  \label{fig:seed_sensitivity}
\end{figure}

\textbf{Hyperparameter optimization and learning schedule.}
Hyperparameters were selected via a grid search over learning rates
$\{5\times10^{-6}, 1\times10^{-5}, 3\times10^{-5}, 5\times10^{-5}\}$
and batch sizes $\{8, 16, 32\}$, each run for 5 epochs.
Figure~\ref{fig:hp_grid} shows validation RMSE across all 12
configurations.
The optimal configuration ($\text{lr}=5\times10^{-5}$, batch~$=32$) is used for all reported results.
Learning rate goes through a linear warmup schedule for the first epoch and then linearly decays to zero over the
remaining epochs, following the standard BERT fine-tuning recipe.
We use AdamW~\cite{kingma2015adam,loshchilov2019adamw} with
above learning rate and weight decay
$\lambda = 0.01$.
We performed five full training runs with different seed values
to assess the weight initialization sensitivity.
Figure~\ref{fig:seed_sensitivity} shows per-epoch validation RMSE
for all five runs with the mean $\pm$ std band establishing the robustness of model training.
All the runs were executed on AWS SageMaker GPU enabled notebook instance (ml.g4dn.12xlarge).

\subsection{Metrics}
We measure the performance of various models using RMSE, R-squared, Acc@5\% and Acc@10\%,
defined as fraction of test samples within an absolute error interval of 0.05 and 0.1 respectively~\cite{joshi2023ngramlstm}.

%% ---------------------------------------------------------------
\section{Experimental Setup}
\label{sec:experiments}

\subsection{Dataset}
For evaluation of the proposed model and benchmarking against other models,
we have taken approx.\ 3.4 million campaigns sent from our digital marketing platform (ActiveCampaign) in the last 1 year.
These campaigns are sent by more than 43,000 companies across 15 industry verticals (e.g., finance, retail, education, healthcare), in six major languages resulting in more than 48 billion emails sent. The dataset has an average open rate
of 20.1\% and a standard deviation of 15.2\% with a distribution having majority of the mass in 0-10\% and 10-20\% bins followed by a long tail of higher open rate bins.

\subsubsection{Bot Open Denoising}
\label{sec:mpp}

A significant fraction of recorded opens are generated by automated
systems rather than human recipients, including Apple Mail Privacy
Protection~\cite{appleMPP}, spam and security scanners operated
by Google and Microsoft, and corporate
link-safety proxies such as Proofpoint and Mimecast.
To prevent the introduction of any bias into the prediction accuracy, we filtered
out about 55\% of all open events using Cloudflare Bot Management~\cite{cloudflare_botscore},
which provides a score between 1 and 99 indicating a decreasing likelihood of bot open.

\subsection{Baseline Models}

We compare the performance against six baseline categories.
\textbf{Statistical baselines} predict the global training-set mean,
the per-industry mean, or the per sender email-domain mean (with fallback to
industry mean for unseen domains), as de-generate models.
TF-IDF + XGBoost extracts unigram/bigram features from the
subject line and pre-header and fits an XGBoost regressor
($n_\text{est}=500$, depth~$=6$).
TF-IDF + SVM uses polynomial kernels with degree-3,
mirroring~\citet{luo2015predictive}.
Bi-LSTM encodes subject and preheader through a
two-layer bidirectional LSTM (hidden 256, embed 128, dropout 0.3),
following~\citet{joshi2023ngramlstm}. Industry vertical and sender's email domain
are appended to the TF-IDF vectors as one-hot encoding.
RoBERTa-base and DistilBERT-base use identical
regression head and fine-tuning recipe to BERT-base.

\subsection{Performance comparison}

Table~\ref{tab:results} reports test-set performance across all
models (best values in bold).
BERT-base achieves RMSE of 0.091 and $R^2$ of 0.63, outperforming
all others with DistilBERT showing very similar performance showing potential
for increased inferencing speed.
RoBERTa performs slightly worse (RMSE 0.093, $R^2$ 0.61), likely
because its single-segment input provides a weaker structural signal
for distinguishing subject line from pre-header.
Bi-LSTM performs quite close to the transformer based model showing
it is able to model the sequential semantics quite well followed by TF-IDF based
ML models where the performance drops due to lack of sequence and attention features.
Among the statistical baselines, sender-domain mean performs surprisingly well
signaling that the recipients engagement is highly dependent on the sender information.
This performance can be partially attributed to skew in the data where about 34\%
of the domains have only a few emails and hence do not have much variance among their open rates.

\begin{table}[h]
\small
\caption{Test-set performance across all models}
\label{tab:results}
\begin{tabular}{lrrrr}
\toprule
\textbf{Model} & \textbf{RMSE} & \textbf{$R^2$} &
\textbf{Acc@5\%} & \textbf{Acc@10\%} \\
\midrule
Sender-domain mean    & 0.110 & 0.46 & 50.9\% & 75.1\% \\
Industry mean         & 0.148 & 0.02 & 25.8\% & 52.5\% \\
Global mean           & 0.149 & 0.00 & 25.1\% & 51.6\% \\
\midrule
TF-IDF + SVM          & 0.119 & 0.36 & 41.9\% & 69.3\% \\
TF-IDF + XGBoost      & 0.122 & 0.32 & 37.6\% & 67.5\% \\
TF-IDF + Ridge        & 0.104 & 0.51 & 50.5\% & 75.9\% \\
Bi-LSTM               & 0.094 & 0.60 & 57.5\% & 81.0\% \\
RoBERTa-base          & 0.093 & 0.61 & 58.6\% & 81.1\% \\
DistilBERT-base       & 0.091 & \textbf{0.63} & 60.9\% & 82.4\% \\
BERT-base (ours)      & \textbf{0.091} & \textbf{0.63} & \textbf{61.9\%} & \textbf{82.7\%} \\
\bottomrule
\end{tabular}
\end{table}

\subsection{Ablation Study}

Table~\ref{tab:ablation} reports the impact of removing each of the input signals
and measures their relative contributions.
Sender email domain causes the largest degradation
($\Delta\text{RMSE}=+0.015$, $\Delta\text{Acc@10\%}=-6.2\%$),
confirming the statistical baseline discussion above that sender identity encodes strong prior information
about open probability.
Removing pre-header causes a meaningful but smaller degradation
($\Delta\text{RMSE}=+0.003$, $\Delta\text{Acc@10\%}=-0.9\%$),
establishing that pre-header text contributes independent predictive
signal beyond the subject line alone.
Stripping personalization tokens and emoji produces
($\Delta\text{RMSE}=+0.001$, $\Delta\text{Acc@10\%}=-0.1\%$) indicating that these features
do not materially change the open rate confirming the observations by~\citet{defau2023personalized}.

\begin{table}[ht]
\small
\caption{Ablation Results}
\label{tab:ablation}
\begin{tabular}{lrrrr}
\toprule
\textbf{Variant} & \textbf{RMSE} & \textbf{$\Delta$RMSE}
& \textbf{$R^2$} & \textbf{Acc@10\%} \\
\midrule
Full model (baseline)        & 0.091 & ---    & 0.63 & 82.7\% \\
$-$Preheader                 & 0.093 & +0.003 & 0.61 & 81.8\% \\
$-$Sender domain             & 0.105 & +0.015 & 0.50 & 76.5\% \\
$-$Industry \& sender domain & 0.108 & +0.018 & 0.48 & 75.8\% \\
$-$Personalisation / emoji   & 0.091 & +0.001 & 0.63 & 82.6\% \\
\bottomrule
\end{tabular}
\end{table}

\subsection{Multilingual Generalization}
We trained both mono-lingual as well as multi-lingual open rate prediction model
combining data across all languages using multi-lingual BERT~\cite{mbert} pre-trained version.
Table~\ref{tab:multilingual} captures the number of campaigns available for each
of the languages and compares the accuracy for the models (``-M''
corresponds to the multi-lingual model). We observe that
the multilingual model improves the performance for most of the languages
and the improvement is highest for FR which has the lowest
number of campaigns. This confirms that the multi-lingual model is able to capture the shared
semantics and structural features across languages and boosts the accuracy for languages
with less data.

\begin{table}[h]
\small
\caption{Performance of the multilingual and monolingual
 models on top 6 most frequent languages}
\label{tab:multilingual}
\setlength{\tabcolsep}{4pt}
\begin{tabular}{lrrrrr}
\toprule
\textbf{Language} & \textbf{Campaigns} & \textbf{RMSE} & \textbf{RMSE-M}
& \textbf{$R^2$} & \textbf{$R^2$-M}  \\
\midrule
English (EN)    & 1,951,900 & 0.091 & 0.090 & 0.631 & 0.637 \\
Portuguese (PT) &   447,076 & 0.087 & 0.087 & 0.530 & 0.532 \\
Spanish (ES)    &   299,198 & 0.094 & 0.092 & 0.657 & 0.677 \\
German (DE)     &   281,288 & 0.094 & 0.089 & 0.626 & 0.660 \\
Dutch (NL)      &   226,237 & 0.099 & 0.098 & 0.591 & 0.599 \\
French (FR)     &   154,822 & 0.098 & 0.091 & 0.590 & 0.641 \\
\bottomrule
\end{tabular}
\end{table}

%% ---------------------------------------------------------------
\section{Explainability and Recommendations}
\label{sec:attribution}

\begin{figure}[h]
  \centering
  \includegraphics[width=\columnwidth]{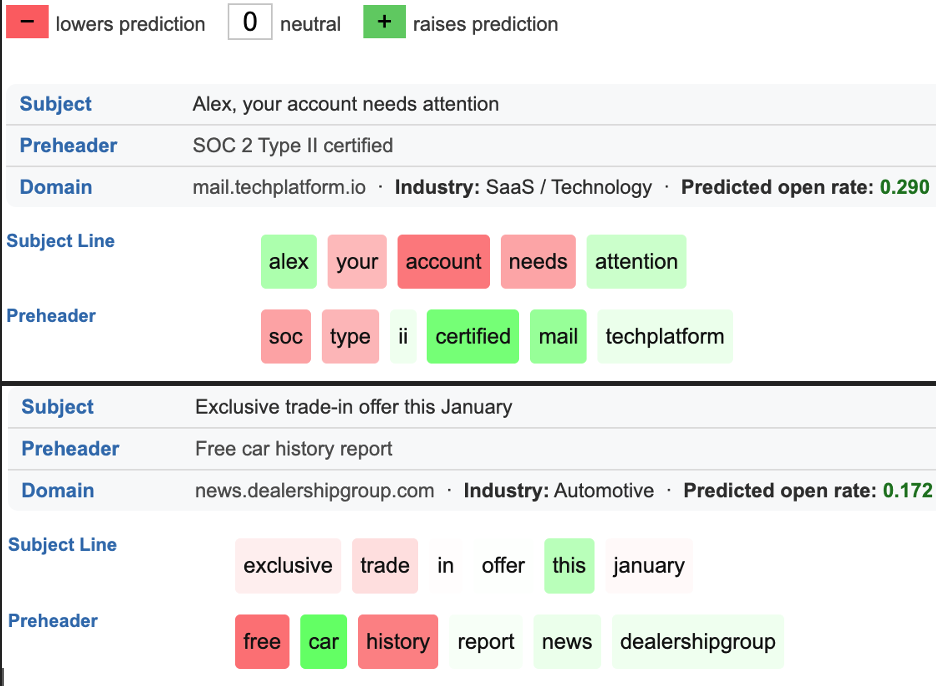}
  \caption{Word attribution heat map:
  Green words drive the open rate up while red drive down.
  Sender-domain tokens are shown at the end of the preheader row.}
  \label{fig:ig_heatmap}
\end{figure}

We provide an explainability framework for the predictions using word level
attribution scores computed using Integrated Gradients~(IG) technique applied
to the BERT embedding layer~\cite{sundararajan2017axiomatic}. IG provides
the scores at token level which are then combined to surface word level scores.
Figure~\ref{fig:ig_heatmap} shows IG attributions for
two example campaigns: a SaaS security notification
and an Automotive trade-in offer.
In the SaaS example, with a higher predicted open rate (0.29 vs.\ 0.17 for the Automotive example),
the two most strongly positive words in the entire sequence (shown in dark green) are
\textit{certified}, from the preheader ``SOC 2 Type II certified'', and
\textit{mail}, a generic subdomain token from the sender domain \texttt{mail.techplatform.io}.
The attribution for \textit{certified} exceeds that of any individual subject line token.
The subject line itself is mixed: the personalization token
\textit{alex} and \textit{attention} are positive, while
\textit{account} and \textit{needs} suppress the prediction,
suggesting the model has learned that account-problem framing
carries uncertainty.
This example suggests that the preheader can supply trust and credibility
cues that the subject line lacks, which is consistent with the ablation
results in Table~\ref{tab:ablation}. Two hand-picked examples are illustrative
rather than conclusive.
In the Automotive example, the single most influential token
across the entire sequence is \textit{car} in the preheader,
rendered in the deepest green in the figure.
Simultaneously, \textit{free} and \textit{history} in the
preheader are strongly negative, which fits the common practitioner view
that promotional words such as \textit{free} hurt engagement, though we do not
claim the model learned this from pre-training rather than from the open-rate data,
illustrating that the model can identify both beneficial and detrimental
signals within the same field.
In both examples, the company-name tokens of the sender domain (\textit{techplatform},
\textit{dealershipgroup}) carry near-neutral attribution. The generic subdomain
token \textit{mail} is the exception, which shows that domain tokens can
contribute and not only identify the sender.

These insights enable surfacing strong recommendations
for campaign compositions. For example, pre-header text should add
specific credibility or category signals not already present in the subject line ---
tokens such as \textit{certified} in SaaS contexts, while repetition of subject
themes contributes little.
On the other hand, the word \textit{free} receives negative attribution
across multiple examples, suggesting a spam-signal
which is worth validating through A/B testing to decide on how to use.

%% ---------------------------------------------------------------
\section{Conclusion}
\label{sec:conclusion}

The proposed approach to combine subject line, pre-header text, industry and sender domain
through BERT shows strong potential to predict email open rate and beats other baseline models
by a wide margin. When combined with attribution analysis this approach can be used to
surface useful recommendations for campaign composition helping the advertisers.
We plan to extend this work to jointly model open rate and click rate prediction in a multi-task learning
framework which will use the full body of email in addition to subject-line and pre-header segments.

\bibliographystyle{plainnat}
\bibliography{references}

@inproceedings{vaswani2017attention,
  author    = {Vaswani, Ashish and Shazeer, Noam and Parmar, Niki and
               Uszkoreit, Jakob and Jones, Llion and Gomez, Aidan N. and
               Kaiser, {\L}ukasz and Polosukhin, Illia},
  title     = {Attention Is All You Need},
  booktitle = {Advances in Neural Information Processing Systems
               (NeurIPS)},
  year      = {2017},
  volume    = {30},
  pages     = {5998--6008},
  publisher = {Curran Associates},
  url       = {https://papers.nips.cc/paper/7181-attention-is-all-you-need}
}

@article{srivastava2014dropout,
  author    = {Srivastava, Nitish and Hinton, Geoffrey and Krizhevsky,
               Alex and Sutskever, Ilya and Salakhutdinov, Ruslan},
  title     = {Dropout: A Simple Way to Prevent Neural Networks from
               Overfitting},
  journal   = {Journal of Machine Learning Research},
  year      = {2014},
  volume    = {15},
  number    = {56},
  pages     = {1929--1958},
  url       = {https://www.jmlr.org/papers/v15/srivastava14a.html}
}

@inproceedings{kingma2015adam,
  author    = {Kingma, Diederik~P. and Ba, Jimmy},
  title     = {Adam: A Method for Stochastic Optimization},
  booktitle = {Proceedings of the 3rd International Conference on
               Learning Representations ({ICLR})},
  year      = {2015},
  url       = {https://arxiv.org/abs/1412.6980}
}

@inproceedings{loshchilov2019adamw,
  author    = {Loshchilov, Ilya and Hutter, Frank},
  title     = {Decoupled Weight Decay Regularization},
  booktitle = {Proceedings of the 7th International Conference on Learning
               Representations (ICLR)},
  year      = {2019},
  url       = {https://openreview.net/forum?id=Bkg6RiCqY7}
}

@inproceedings{devlin2019bert,
  author    = {Devlin, Jacob and Chang, Ming-Wei and Lee, Kenton and
               Toutanova, Kristina},
  title     = {{BERT}: Pre-training of Deep Bidirectional Transformers
               for Language Understanding},
  booktitle = {Proceedings of the 2019 Conference of the North {A}merican
               Chapter of the Association for Computational Linguistics:
               Human Language Technologies (NAACL-HLT)},
  year      = {2019},
  pages     = {4171--4186},
  publisher = {Association for Computational Linguistics},
  doi       = {10.18653/v1/N19-1423}
}

@article{mbert,
  author       = {Telmo Pires and
                  Eva Schlinger and
                  Dan Garrette},
  title        = {How multilingual is Multilingual BERT?},
  journal      = {CoRR},
  volume       = {abs/1906.01502},
  year         = {2019},
  url          = {http://arxiv.org/abs/1906.01502},
  eprinttype   = {arXiv},
  eprint       = {1906.01502},
  bibsource    = {dblp computer science bibliography, https://dblp.org}
}

@inproceedings{sundararajan2017axiomatic,
  author    = {Sundararajan, Mukund and Taly, Ankur and Yan, Qiqi},
  title     = {Axiomatic Attribution for Deep Networks},
  booktitle = {Proceedings of the 34th International Conference on
               Machine Learning (ICML)},
  year      = {2017},
  pages     = {3319--3328},
  series    = {Proceedings of Machine Learning Research},
  volume    = {70},
  publisher = {PMLR}
}

@inproceedings{balakrishnan2014learning,
  author    = {Balakrishnan, Raju and Parekh, Rajesh},
  title     = {Learning to Predict Subject-Line Opens for Large-Scale
               Email Marketing},
  booktitle = {Proceedings of the 2014 {IEEE} International Conference
               on Big Data},
  year      = {2014},
  pages     = {579--584},
  publisher = {IEEE},
  doi       = {10.1109/BigData.2014.7004277}
}

@InProceedings{luo2015predictive,
author="Luo, Xiao
and Nadanasabapathy, Revanth
and Zincir-Heywood, A. Nur
and Gallant, Keith
and Peduruge, Janith",
editor="Japkowicz, Nathalie
and Matwin, Stan",
title="Predictive Analysis on Tracking Emails for Targeted Marketing",
booktitle="Discovery Science",
year="2015",
publisher="Springer International Publishing",
address="Cham",
pages="116--130",
isbn="978-3-319-24282-8"
}

@inproceedings{conceicao2019factors,
  author    = {Concei{\c{c}}{\~a}o, Andreia and Gama, Jo{\~a}o},
  title     = {Main Factors Driving the Open Rate of Email Marketing Campaigns},
  booktitle = {Proceedings of the 22nd International Conference on Discovery Science
               (DS 2019)},
  year      = {2019},
  pages     = {145--154},
  series    = {Lecture Notes in Computer Science},
  volume    = {11828},
  publisher = {Springer},
  doi       = {10.1007/978-3-030-33778-0_12}
}

@article{paulo2022leveraging,
title = {Leveraging email marketing: Using the subject line to anticipate the open rate},
journal = {Expert Systems with Applications},
volume = {207},
pages = {117974},
year = {2022},
issn = {0957-4174},
doi = {https://doi.org/10.1016/j.eswa.2022.117974},
url = {https://www.sciencedirect.com/science/article/pii/S0957417422012040},
author = {M. Paulo and Vera L. Miguéis and Ivo Pereira},
}

@article{joshi2023ngramlstm,
  title   = {{Ngram-LSTM} Open Rate Prediction Model ({NLORP}) and {Error\_accuracy} metric: Simple, effective, and easy to implement approach to predict open rates for marketing email},
  author  = {Joshi, Shubham and Banerjee, Indradumna},
  year    = {2023},
  journal = {arXiv preprint arXiv:2302.00651},
  eprint  = {2302.00651},
  archivePrefix = {arXiv},
  primaryClass  = {cs.IR},
  url     = {https://arxiv.org/abs/2302.00651}
}

@inproceedings{santos2024learning,
  author    = {Santos, Daniel V. O. and Brand{\~a}o, Wheidima C.},
  title     = {Learning to Predict Email Open Rates Using Subject
               and Sender},
  booktitle = {Proceedings of the 20th International Conference on
               Web Information Systems and Technologies (WEBIST)},
  year      = {2024},
  pages     = {59--70},
  publisher = {SCITEPRESS},
  doi       = {10.5220/0012945700003825}
}

@article{sahni2018personalization,
  author    = {Sahni, Navdeep S. and Wheeler, S. Christian and
               Chintagunta, Pradeep K.},
  title     = {Personalization in Email Marketing: The Role of
               Noninformative Advertising Content},
  journal   = {Marketing Science},
  year      = {2018},
  volume    = {37},
  number    = {2},
  pages     = {236--258},
  publisher = {INFORMS},
  doi       = {10.1287/mksc.2017.1066}
}

@article{defau2023personalized,
  author    = {Defau, Laurens and others},
  title     = {Personalized Subject Lines in Email Marketing},
  journal   = {Marketing Letters},
  year      = {2023},
  publisher = {Springer},
  doi       = {10.1007/s11002-023-09701-7}
}

@misc{appleMPP,
  author       = {{Apple Inc.}},
  title        = {Mail Privacy Protection},
  year         = {2021},
  howpublished = {\url{https://www.apple.com/legal/privacy/data/en/mail-privacy-protection/}},
}

@misc{cloudflare_botscore,
  author       = {{Cloudflare, Inc.}},
  title        = {Bot Scores},
  howpublished = {Cloudflare Developer Documentation.
                  \url{https://developers.cloudflare.com/bots/concepts/bot-score/}},
  year         = {2024},
  note         = {Accessed: March 2026}
}

@techreport{getresponse2020,
  author      = {{GetResponse}},
  title       = {Email Marketing Benchmarks},
  institution = {GetResponse},
  year        = {2020},
  note        = {Analysis of 5.5 billion emails sent July 2019--June 2020,
                 126 countries, 19 industries. Available at
                 \url{https://www.getresponse.com/resources/reports/email-marketing-benchmarks}},
}

\end{document}